\RequirePackage{import}
\documentclass{IEEEtran}

\usepackage{cite}
\usepackage{amsmath,amssymb,amsfonts}
\usepackage{algorithmic}
\usepackage{graphicx}
\usepackage{textcomp}
\def\BibTeX{{\rm B\kern-.05em{\sc i\kern-.025em b}\kern-.08em
    T\kern-.1667em\lower.7ex\hbox{E}\kern-.125emX}}

\usepackage{booktabs}
\usepackage{url}
\usepackage[table]{xcolor}   
\usepackage{tikz}
\usetikzlibrary{positioning,arrows.meta,fit,calc}
\usepackage{siunitx}
\usepackage{amsthm}
\usepackage{microtype}
\usepackage{hyperref}

\definecolor{kgcol}{HTML}{0072B2}     
\definecolor{pmcol}{HTML}{D55E00}     
\definecolor{wikicol}{HTML}{009E73}   
\definecolor{nmcol}{HTML}{7F7F7F}     
\definecolor{memcol}{HTML}{E69F00}    
\definecolor{llmcol}{HTML}{8B1A1A}    
\definecolor{hm}{HTML}{2A7AB0}        

\newcommand{\llmtag}{\colorbox{llmcol}{\textcolor{white}{\footnotesize\bfseries LLM}}}
\newcommand{\nollmtag}{\fcolorbox{black!45}{white}{\textcolor{black!60}{\footnotesize\bfseries no LLM}}}

\newtheorem{property}{Property}
\newtheorem{definition}{Definition}

\begin{document}

\title{A Controlled Evaluation of Memory Architectures\\
for Embodied Long-Horizon Planning}

\author{\textbf{Raphael Schwalb$^{1}$}
        \quad \textbf{Duleesha Gunaratne$^{1}$}
        \quad \textbf{Lucas Cooper$^{1}$} 
        \textbf{Jeremia Yovinus$^{1}$} 
        \quad \textbf{Leimin Tian$^{1,3}$} \\
        \quad \textbf{Dana Kuli\'c$^{1,3}$} 
        \textbf{Madhawa Perera$^{3}$} 
        \quad \textbf{Brandon Matthews$^{\dagger, 3}$}
        \quad \textbf{Kavindie Katuwandeniya$^{\dagger, 1, 3}$}
        \\ [2pt] {\small $^{\dagger}$Equal supervision \quad
  $^{1}$Monash University \quad $^{3}$CSIRO Robotics}
}

\maketitle

\begin{abstract}
Memory lets an embodied agent that plans with a language model reuse what
it learned in earlier tasks. 
Many memory designs exist, but each has been evaluated with its own agent, model, prompts and tasks, so the effect of the memory itself is hard to isolate. 
We present an evaluation framework in which only the memory architecture varies, and use it to compare a knowledge graph, a procedural memory and HomeWiki, a structured LLM wiki memory that we propose, on household tasks in text-based ALFWorld. In each of three replicates, a fresh memory learns from 500 training tasks, is frozen, and 
is tested on 134 tasks in unseen rooms. The knowledge graph and the
wiki raise the success rate almost equally, 
from 11.4\% with no memory to about 50\%, and most of that gain comes from telling the agent where to look. 
The procedural memory gains far less. 
The wiki needs 7.1\% of the graph's memory-side model calls to build, 
and after training a person can find and fix a faulty page by hand.
\end{abstract}


\section{Introduction}

\IEEEPARstart{R}{esearch} into large language models (LLMs) for embodied long-horizon task planning is gaining attention, as this type of planning enables robots to perform more complex tasks in the real world \cite{empowered}. In 1971, STRIPS defined a classical form for embodied task planning, in which a planner searches over operators with preconditions and effects to reach a goal state \cite{strips}. PDDL (Planning Domain Definition Language) later fixed a shared language for task planning domains, enabling planners to be compared on the same problems, and was extended for domains where actions take time \cite{pddl}. A classical planner requires a complete and correct model of its domain, which a robot entering an unfamiliar house will not have. An LLM is the opposite, with broad knowledge of households and no requirement for a formal domain model \cite{zeroshot}. Huang et al.\ found that the intrinsic knowledge of LLMs could be applied to embodied task planning. When provided a hand-written exemplar for a similar task, the LLM could construct a plausible plan \cite{zeroshot}.

However, it has been established that out-of-the-box LLM agents have difficulties with long-horizon task planning \cite{planandact}. These tasks require multi-step reasoning over incomplete information about the environment, and while LLMs can use their commonsense knowledge to make assumptions, this often generalises poorly to unseen environments \cite{commonsense}. Additionally, without a record of past experiences, LLMs must freshly explore the environment at each new task, and 
they tend to repeat mistakes they have made before \cite{memoryautonomous}. 
In-context learning can partially address this, but keeping everything the LLM knows about the environment in its context is computationally inefficient in robotics \cite{empowered}.

Memory has been shown to improve the success rates of LLM agents \cite{arigraph,macla} and how well they recall their past actions \cite{empowered}. 
It accumulates knowledge from past experiences, informing how certain task types might be completed and the likely locations of targets in partially observable environments \cite{beliefmem}. 
However, existing studies have evaluated agent memory with different datasets, experimental protocols and metrics, 
making it difficult to benchmark memory architectures for embodied long-horizon task planning \cite{memoryautonomous}. 

Thus, we develop a unified evaluation framework which varies an agent's memory architecture 
while holding all other components fixed, so that differences between arms are directly comparable. The memories we compare are long-term. They persist across tasks and are built from past episodes, while the harness provides current task history to every agent in the same way. 
With this framework we compare three architectures---a knowledge graph of facts \cite{arigraph,optimus}, a procedural memory of reusable procedures \cite{macla}, and an LLM wiki of plain-text pages that the model writes and maintains \cite{llmwiki}
---across six families of long-horizon household tasks from the ALFWorld environment \cite{alfworldpaper}. 

All observations, states and actions are text, so we study language-only planning and leave perception aside. ALFWorld's authors show that a policy trained on the text version transfers to the visual one \cite{alfworldpaper}, so the planning problem survives the change of medium while perception errors, which have nothing to do with memory, minimally affect the score. 

With the implementation scaffold, the action model, the prompt budget and the task sequence all held fixed, we 
pose the following research question: How do memory architectures for task planning agents compare when brought to a fair baseline, and what insights can be drawn from such a comparison?

Our contributions are: 

\begin{enumerate}
\item A benchmarking framework for LLM-based embodied task planning where the implementation scaffold, action model, context budget and task sequence are held fixed by configuration control.

\item HomeWiki, an LLM wiki memory architecture for embodied task planning, in which an agent's own episodes are 
merged into human-readable topic pages, 
adapting a recent wiki design \cite{llmwiki}.

\item A comparison of three memory architectures under our framework over three replicates, reporting success rate, steps, memory-side model calls, tokens, time, and store
inspectability 
together.

\item A demonstration that a human-readable store can be corrected after training, in which rewriting one faulty page by hand recovered its task family without retraining, 
a far easier adjustment than the other two architectures we compare allow.

\end{enumerate}

Our code and analysis scripts are available \href{https://github.com/csiro-robotics/embodied-memory-harness}{online}\footnote{\url{https://github.com/csiro-robotics/embodied-memory-harness}}.

\section{Related Work}

Here we review current research and evaluation of memory architectures for long-horizon task planning. 

 \subsection{Memory architectures}

Memory for LLM agents is often divided into types borrowed from human memory \cite{memoryautonomous}. Episodic memory records specific past experiences, semantic memory records general facts, and procedural memory records reusable skills. The division is Tulving's, who argued from human studies that memory should be represented by three systems rather than one store used in several ways
\cite{tulving}. SOAR carried a similar split into an engineered agent, holding procedural knowledge as production rules apart from a working memory of the current situation \cite{soar}. More recently, stores have been structured to be written to and read by LLM agents, specifically for task planning purposes \cite{reflexion}. 

For episodic memory, 
P-RAG adds the most similar past ALFRED attempts to the agent's prompt, showing where objects were seen and which actions were used \cite{prag}. It retrieves whole past attempts rather than lessons drawn from them, so each retrieval puts a complete episode into the prompt. On ALFWorld, Reflexion keeps written reflections between retries of a task \cite{reflexion}, and ExpeL distils training attempts into reusable insights \cite{expel}. Reflexion's reported success is the best over several such retries, so it is not comparable with a protocol that allows one attempt. Neither keeps a store that is maintained across task families, so what each learns stays tied to the task or the training set it came from.

Graphs are a common way to store semantic knowledge \cite{instruct,karma}. In text games, AriGraph builds a knowledge graph as the agent explores \cite{arigraph}. The graph holds facts and links them to the observations they came from, so it combines both semantic and episodic memory. 
At each step, the most relevant facts and observations 
are retrieved to help plan the next sub-goal. In Minecraft, Optimus-1 keeps knowledge in a hierarchical graph alongside summaries of past experiences, 
and uses it to break a task into sub-goals \cite{optimus}. However, AriGraph was tested with GPT-4 \cite{arigraph}, and Optimus-1 fills part of its graph from the Minecraft Wiki \cite{optimus}, so it is unclear how well a small model can build such a graph alone. Both grow their graph while the agent acts, and AriGraph searches it at every step, so neither reports what a graph is worth once frozen, nor what the search costs on a robot. 

Procedural memory records how tasks can be performed. MACLA distils reusable procedures from past attempts, tracks how often each one succeeds, and selects the most promising procedure for a new task \cite{macla}. It also compares successful and failed attempts to correct its procedures. Its authors note that the model can write preconditions the task does not need, which makes the agent waste actions \cite{macla}. MACLA's ALFWorld results come from a store that keeps learning through the test stream, so how much of its gain survives a frozen store is untested.
Voyager showed the same idea at a larger scale in Minecraft, where the agent writes each skill as code and calls it again when a similar task appears \cite{voyager}, making the store executable but not readable as prose. 

The LLM wiki is a recent pattern in which an agent 
keeps its knowledge as linked text pages that it maintains itself, and that people can read \cite{llmwiki}. The pattern was set out in a short public note with no evaluation, rather than in a reviewed paper, which is one reason we build and test it here. 
It follows work that prepares knowledge in advance rather than retrieving raw documents at run time \cite{dontdorag}, and memories made of notes that a model writes and links itself \cite{amem}. Since the model rewrites these pages itself, regular checks are needed to identify contradictions and outdated information \cite{llmwiki}.

WiCER uses an iterative loop to reduce the information lost when a model compiles its pages \cite{wicer}, and WikiSkill uses a wiki of past agent experience to keep refining a set of skills \cite{wikiskill}. WiCER's task is to compile documents rather than to act in an environment, so its gains are not an agent result. 
WikiSkill's own ablation found that giving its inference agent access to the wiki during training lowered the average score across four benchmarks from $63.7$ to $60.9\%$, which it attributes to trajectories that teach its skill proposer less. While WikiSkill and our design both test on ALFWorld, 
they explore divergent ways that a wiki can be structured.
In our wiki, the pages are the memory the agent reads before each episode, 
not a source for refining separate skills, so editing a page changes what the agent reads next. 
To our knowledge, no study has compared a wiki memory with graph and procedural memories for embodied task planning. 

We compare one architecture from each of 
the graph, procedural and wiki approaches. AriGraph and Optimus-1 are the graph memories most directly aimed at agents acting in an environment, and MACLA reports strong results on ALFWorld itself, while the wiki alone keeps its whole store as pages a person can edit. Each system was tested with a different model, prompt and task set, so their gains cannot be compared or attributed to memory alone. Few report what a store cost to build beside what it gained, and those that do measure differently. While MACLA times its memory construction at $56$ seconds \cite{macla}, that excludes production of the $2{,}851$ trajectories it compresses.

\subsection{Evaluation frameworks}

Memory benchmarks outside embodied settings test recall in long conversations \cite{locomo}, factual against reflective memory \cite{membench} and multi-session agentic tasks \cite{memoryarena}, none of which asks for a plan to be carried out in a room. Planning benchmarks have tended the other way, towards abstraction. Blocksworld asks a planner to stack labelled blocks into a target arrangement \cite{blocksworld} and PlanBench poses that family of problems to language models \cite{planbench}, so neither carries the clutter or the partial view of a house. ALFRED pairs household tasks with natural language instructions and egocentric vision \cite{alfredpaper}, and ALFWorld, which we use, maps those tasks to a text-based interface \cite{alfworldpaper}.

The closest existing evaluation is Evo-Memory \cite{evomemory}, which runs more than ten memory modules on ten datasets spanning ``factual knowledge, reasoning, mathematics, programming, and goal-oriented interaction''. 
The main difference is that Evo-Memory's modules keep learning during the test stream, so later evaluation tasks use experience from earlier ones. 
We instead train each memory on 500 separate tasks, freeze it, and test it in rooms it has never seen. A robot is deployed with the memory it was given and works in rooms nobody trained it on. Freezing also keeps the score a measure of the architecture rather than of lessons from earlier test tasks, and unseen rooms test whether lessons transfer rather than whether a room's layout is remembered.

As an evaluation of memory systems themselves, EvoMemBench \cite{evomembench} sorts memory benchmarks by scope (within or across episodes) and content (knowledge or execution). 
Ours is cross-episode and execution-oriented, and neither EvoMemBench nor Evo-Memory evaluates an AriGraph-style graph or a wiki. 


\section{Problem Formulation}
\label{sec:formulation}

A graph of facts and a library of procedures share no structure, so they cannot be compared part by part. The definitions below reduce the comparison to one question, which is what each architecture writes into the prompt.

This section formalises the embodied language-based task-planning setting, defines a memory architecture as an interface over a frozen agent, and states the conditions under which two architectures may be compared directly. In this study the architecture influences behaviour only through a bounded block of text supplied to the action model. The framework only requires that memory reaches the agent through one metered channel, which could carry embeddings or images.

\subsection{Episodes and the frozen agent}

An agent receives a natural-language task $g \in \mathcal{G}$. 
At step $t$ the environment emits a text observation $o_t \in \mathcal{O}$ together with a set of admissible actions $A_t \subseteq \mathcal{A}$, and the agent selects an action $a_t \in A_t$. 
The episode terminates when the simulator judges $g$ to be complete, or when a step limit $T_{\max}$ is reached. 
ALFWorld states each goal in PDDL as a condition on the environment, 
such as a cup being hot and in a cabinet, and the task succeeds once the condition holds after an action. The episode yields a trajectory $\tau = (g, o_0, a_0, \ldots, o_T) \in \mathcal{T}$ and a binary outcome $y \in \{0,1\}$.

Actions come from a frozen language model $\pi$ (Section~\ref{sec:loop}) applied to a prompt assembled by a deterministic constructor $\rho$, which also adds a fixed system instruction 
with one answer-format example:
\begin{equation}
a_t \;=\; \pi\big(\rho(g,\, p_t,\, h_t,\, m_t,\, o_t,\, A_t)\big),
\label{eq:policy}
\end{equation}
where $p_t = \Psi(o_{0:t},\, a_{0:t-1})$ denotes a rule-based progress summary built from the simulator's replies and the agent's recent actions, $h_t$ is the $H$ most recent actions ($a_{t-H}, \dots, a_{t-1}$), each paired with the observation that followed it, and $m_t$ is the memory text. $m_t$ is drawn from $\mathcal{M}$, the space of finite natural-language strings 
admitted to the prompt's memory slot. 
The summary function $\Psi$ belongs to the harness and is identical across arms, including the control (Section~\ref{sec:loop}). The action model $\pi$ runs at temperature $0$, so the same prompt yields the same action. 
All learning available to the agent therefore resides in $m_t$, and 
any behavioural difference between two arms must be traced to that quantity.

\subsection{Definition of a memory architecture}

\begin{definition}[Memory architecture]
\label{def:arch}
A memory architecture is a tuple $M = (\mathcal{S}, \sigma_0, \textup{\textsc{retrieve}}, \textup{\textsc{update}})$ in which $\mathcal{S}$ is a space of stores, whose structure is particular to
the architecture, and $\sigma_0 \in \mathcal{S}$ is the initial store. 
We refer to the persistent state an architecture maintains across episodes as its \emph{store}. 
The two operations are
\begin{align}
\textup{\textsc{retrieve}} &: \mathcal{S} \times \mathcal{G} \times \mathcal{O}
  \times 2^{\mathcal{A}} \times \mathbb{N} \;\rightarrow\; \mathcal{M},
  \label{eq:retrieve}\\
\textup{\textsc{update}} &: \mathcal{S} \times \mathcal{T} \times \{0,1\}
  \;\rightarrow\; \mathcal{S}.
  \label{eq:update}
\end{align}
\end{definition}

The operation $\textsc{retrieve}$ is invoked before each step and returns the text to be placed in the prompt. Its inputs are the store, the task, the current observation, the admissible actions (an element of $2^{\mathcal{A}}$, the set of all action subsets) and the step index, which lets an architecture treat the start of an episode 
differently. 
It cannot change the store, so nothing seen during an episode is learned until it ends. 
$\textsc{update}$ runs after each training episode on the pair $(\tau, y)$, the only learning signal any architecture receives, and returns the new store.

\subsection{The injection gate}

The block $m_t$ in \eqref{eq:policy} 
is routed through an \emph{injection gate}, 
which truncates the returned text to $B$ tokens,
\begin{equation}
m_t \;=\; \mathrm{cut}_B\big(\textsc{retrieve}(\sigma, g, o_t, A_t, t)\big),
\label{eq:gate}
\end{equation}
where $\mathrm{cut}_B$ 
retains the leading $B$ tokens of its argument and discards the remainder, and where we suppress the episode index on $\sigma$ wherever it is not required. 

The gate equalises the prompt allowance, so no arm gains an advantage by returning more text.

\subsection{Properties of the setting}

\begin{property}[Encapsulation]
\label{prop:encap}
By \eqref{eq:policy} and \eqref{eq:gate}, the action model depends on a memory architecture only through $m_t$, a string of at most $B$ tokens. The internal behaviour of an architecture is otherwise unconstrained. It may query a language model, compute embeddings, or traverse a graph. Whatever it computes, however, must be expressed in at most $B$ tokens of natural language.
\end{property}

Property~\ref{prop:encap} is what makes architectures with unrelated representations comparable.


Equation~\eqref{eq:policy} puts no cost on computation inside $\textsc{update}$ or $\textsc{retrieve}$, so success rate alone cannot penalise it, and we meter it separately. Let $n^{\text{act}}$ denote the language-model calls that select actions, one per step, and $n^{\text{mem}}$ the calls issued within the two operations of Definition~\ref{def:arch}. 
Memory calls during evaluation add latency and compute on the robot while it acts. Section~\ref{sec:results} reports $n^{\text{mem}}$ for training and evaluation separately.

\subsection{Controlled comparison}
\label{sec:controlled}

\subsubsection{The harness \texorpdfstring{$\mathcal{H}$}{H}}

The agent draws tasks from two ordered sequences fixed in advance: a training
set $\mathcal{D}_{\text{tr}}$ and an evaluation set $\mathcal{D}_{\text{ev}}$,
whose environments do not appear in $\mathcal{D}_{\text{tr}}$. 
Both sets are fixed lists, ordered by a seed that is the same for every arm, so every arm sees the same tasks in the same order. 
Collecting these with the fixed components introduced above, we write the
harness as
\begin{equation}
\mathcal{H} \;=\; \big(\pi,\, \rho,\, \Psi,\, B,\, T_{\max},\, H,\,
\mathcal{D}_{\text{tr}},\, \mathcal{D}_{\text{ev}},\, \text{seed}\big).
\label{eq:harness}
\end{equation}

The framework holds $\mathcal{H}$ fixed and varies $M$ alone. 
It constrains the system's components, not the trajectories they produce, so two arms diverge from the first step at which their memory text differs. Presented with the same history, any two arms assemble the same prompt except for $m_t$, since every other argument to $\rho$ comes from the harness or the environment.
A difference in outcome is therefore attributable to the memory architecture rather than to the implementation scaffold, the prompt budget, 
the action model or the task sequence, which have differed across prior studies.

\subsubsection{Training and evaluation loop}

Training runs for $N_{\text{tr}}$ episodes from $\mathcal{D}_{\text{tr}}$ with the store writable, so that $\sigma_k = \textsc{update}(\sigma_{k-1}, \tau_k, y_k)$ for $k = 1, \ldots, N_{\text{tr}}$. 
The store is then saved and reloaded read-only,
\begin{equation}
\sigma^{\star} \;=\; \textsc{freeze}\big(\sigma_{N_{\text{tr}}}\big),
\label{eq:freeze}
\end{equation}
and held fixed across $N_{\text{ev}}$ evaluation tasks $\mathcal{D}_{\text{ev}}$
for which $\textsc{update}$ is never invoked. The harness also hashes the store before and after 
evaluation, and rejects any run whose store changed. 
Figure~\ref{fig:formulation} shows both loops.

\definecolor{trcol}{HTML}{1B6CA8}   
\definecolor{evcol}{HTML}{B45309}   

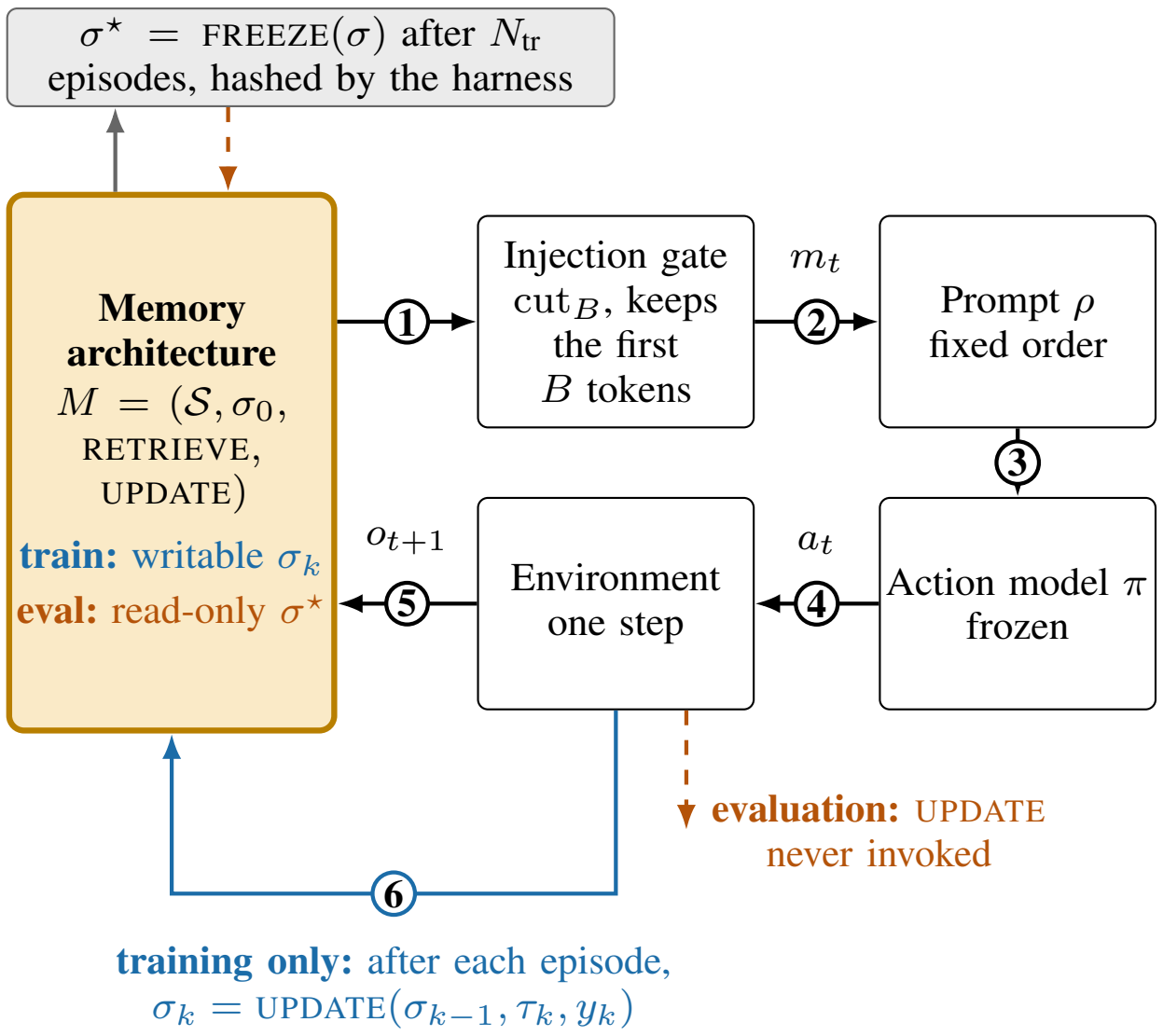
\begin{figure}[!htb]
\centering
\begin{tikzpicture}[
  font=\footnotesize,
  bx/.style  ={draw, rounded corners=2pt, align=center, text width=18.5mm,
               minimum height=15mm, inner sep=1.5pt, fill=white},
  mem/.style ={draw=memcol!80!black, very thick, rounded corners=3pt,
               align=center, text width=22mm, minimum height=38mm,
               inner sep=1.5pt, fill=memcol!22},
  ar/.style  ={-{Latex[length=1.8mm]}, thick},
  trflow/.style={-{Latex[length=1.8mm]}, thick, draw=trcol},
  evflow/.style={-{Latex[length=1.8mm]}, thick, draw=evcol, dashed},
  stepn/.style={circle, draw, fill=white, inner sep=0.6pt, font=\footnotesize\bfseries},
  lab/.style ={align=center},
]

\node[mem] (mem) at (0,0) {\textbf{Memory}\\\textbf{architecture}\\[1pt]
  $M = (\mathcal{S}, \sigma_0,$\\ $\textsc{retrieve},$\\ $\textsc{update})$\\[4pt]
  {\color{trcol}\textbf{train:} writable $\sigma_k$}\\[2pt]
  {\color{evcol}\textbf{eval:} read-only $\sigma^{\star}$}};

\node[bx] (gate)   at (31.5mm,  10mm) {Injection gate\\ $\mathrm{cut}_B$, keeps the first $B$ tokens};
\node[bx] (prompt) at (60mm,  10mm) {Prompt $\rho$\\ fixed order};
\node[bx] (model)  at (60mm, -10mm) {Action model $\pi$\\ frozen};
\node[bx] (env)    at (31.5mm, -10mm) {Environ\-ment\\ one step};

\draw[ar] (mem.east |- gate.west) -- node[stepn, midway]{1} (gate.west);
\draw[ar] (gate) -- node[stepn, midway]{2}
  node[lab, midway, above=2.2mm]{$m_t$} (prompt);
\draw[ar] (prompt) -- node[stepn, midway]{3} (model);
\draw[ar] (model) -- node[stepn, midway]{4}
  node[lab, midway, above=2.2mm]{$a_t$} (env);
\draw[ar] (env.west) -- node[stepn, midway]{5}
  node[lab, midway, above=2.2mm]{$o_{t+1}$}
  (mem.east |- env.west);

\draw[trflow] (env.south) -- ++(0,-13mm) -| node[stepn, pos=0.25]{6}
  node[lab, pos=0.25, below=2.4mm, text=trcol]
  {\textbf{training only:} after each episode,\\
   $\sigma_k = \textsc{update}(\sigma_{k-1}, \tau_k, y_k)$}
  (mem.south);
\draw[evflow] ($(env.south)+(5mm,0)$) -- ++(0,-8.5mm)
  node[lab, anchor=west, text=evcol, xshift=0.5mm]
  {\textbf{evaluation:} $\textsc{update}$\\ never invoked};

\node[draw=black!60, rounded corners=2pt, align=center, text width=42mm,
      inner sep=1.5pt, fill=black!8, anchor=south west]
  (fz) at ($(mem.north west)+(0,6mm)$)
  {$\sigma^{\star} = \textsc{freeze}(\sigma)$ after $N_{\text{tr}}$ episodes, hashed by the harness};
\draw[ar, draw=black!60] ([xshift=-4mm]mem.north) -- ([xshift=-4mm]mem.north |- fz.south);
\draw[evflow] ([xshift=4mm]mem.north |- fz.south) -- ([xshift=4mm]mem.north);

\end{tikzpicture}%
\caption{
Proposed framework, with the parts that differ between \textcolor{trcol}{\textbf{training}} and \textcolor{evcol}{\textbf{evaluation}} marked in colour. Everything outside the orange memory architecture belongs to the harness $\mathcal{H}$ of \eqref{eq:harness} and is the same for every arm. The memory reaches the agent only through $m_t$ at step~2 (Property~\ref{prop:encap}). Steps 1 to 5 repeat at most $T_{\max}$ times per episode. 
}
\label{fig:formulation}
\end{figure}

\section{Memory Architectures}
\label{sec:arms}
We evaluate three architectures, each an instance of Definition~\ref{def:arch}, alongside the control $M_{\emptyset}$. They are a knowledge graph (KG), a procedural memory (PM) and HomeWiki (Wiki). The KG and PM adapt published systems, 
but neither runs our protocol as released, so we built both arms from their papers. 
The Wiki is our own implementation, not previously evaluated as memory for embodied task planning. All arms share the system prompt, the progress summary (Section~\ref{sec:loop}) and a keyword task-family classifier. 
No hand-written part of a trained arm states a fact about the environment. Each subsection ends with
an example from replicate~1 for the task \emph{clean some egg and put it in microwave}, which all three memories solved 
and the control did not, and with what we added or omitted.



\subsection{Knowledge graph (KG)}
\label{sec:arm-kg}

The KG records where object types are found, what functions appliances have, and which skill sequence solved each task type. 
It takes memory building and search from AriGraph \cite{arigraph} and knowledge-guided planning from Optimus-1 \cite{optimus}. 
We leave out Optimus-1's 
seeded domain knowledge, which would unfairly advantage the agent.

\textbf{Representation.}
The store is a graph of type-level facts, which describe types of object such as \emph{egg} rather than individual objects such as \emph{egg 1}. Each fact links two names by one of four relations. An object type is \emph{found at} a place, a receptacle \emph{affords} a transformation (e.g., the sinkbasin affords cleaning), a skill \emph{requires} a tool, and one skill \emph{precedes} another (e.g., opening precedes taking). 
Each fact is weighted by how many episodes evidenced it. As in AriGraph, an episodic memory 
keeps every past step with its observation, action and feedback, linked to the facts it produced.

\textbf{Update.}
After each training episode, as in AriGraph, one call per step extracts facts from that step's observation, action and result. A tool fact is kept only if the step's own action used that tool. Facts come from every episode, successful or not, while a family's learned plan is the most frequent skill sequence among its successful episodes only, such as locate, pick up, clean and place.

\textbf{Retrieve.}
At the first step, Optimus-1's knowledge-guided planner makes one call with the task, the observation 
and the part of the graph that concerns this task (the learned plan, the tool and the object's known places). It returns numbered sub-goals for the episode. 
At every step, AriGraph's search embeds the goal and the current observation \cite{nomic}, takes the five most similar facts, and repeats the search from the names in those facts, so it also reaches facts one link further away. Past steps are ranked by AriGraph's relevance score, which favours steps that link to more of the retrieved facts. The memory text gives the plan first, then the three best past steps, then the facts.

\textbf{Example.} The store holds facts such as \emph{sinkbasin affords clean} 
($81$ episodes). For the egg task the memory text began \emph{PLAN: 1. find the egg on countertop 1} [\dots].

\textbf{Additions and omissions.} We added relation types with word lists, a command-to-skill map, a task parser and plan templates. We left out AriGraph's per-game graph, fact deletion and re-planning agent, and Optimus-1's teacher plans, reflector and experience pool. Without fact deletion the store only grows, and a wrong fact, once added, stays in it.

\subsection{Procedural memory (PM)}
\label{sec:arm-pm}

\textbf{Representation.}
The PM records how to carry out sub-tasks, such as cleaning an object, and how often each method worked. Its store is a library of procedures, each with a goal, preconditions such as holding the object, steps, and postconditions such as the object being clean. Object names appear as slots such as \texttt{<object>}, so a procedure learned on a mug applies to a cup. As in MACLA, each procedure keeps a Beta posterior over its chance of success, built from its successes and failures, and meta-procedures chain procedures that often occur together in one task family. We reuse the data structures of the authors' code \cite{macla} and follow the paper where the two differ.

\textbf{Update.}
After each training episode, one call splits the episode's steps into sub-tasks, as in MACLA. A segment from a failed episode is kept only if the simulator acknowledged its key action, the step that performs the effect, such as heating. A new procedure merges into a stored one with the same key action whose embedded goal and conditions are similar \cite{sbert}, or whose steps are identical. Each procedure shown in an episode updates its posterior by whether its key effect, such as the object being cleaned, then occurred. Once a procedure has three successes and three failures, one call compares them, as in MACLA's contrastive refinement, and edits its conditions and steps.

\textbf{Retrieve.}
At every step, 
an embedding search finds the five procedures and meta-procedures most similar to the task and observation, 
and MACLA's expected utility scores them by relevance, past success and an exploration bonus. The best is shown only if its score reaches MACLA's confidence threshold and its preconditions hold. 
Otherwise, the step gets no memory text. In practice, most steps get none, and a task gets none at the start if its best-matching procedure assumes the object is already held.
A meta-procedure follows MACLA's control policy, which continues, skips, repeats or aborts each sub-procedure, 
and we abort a meta-procedure after three failures without progress.

\textbf{Example.} One stored procedure is \emph{clean the \texttt{<object>} in the sink}, with the precondition \emph{\texttt{<object>} is in inventory}. 
For the egg task, the first procedure to pass did so at step~8, and it left out the clean step, \emph{take the first egg from the coffeetable} [\dots].

\textbf{Additions and omissions.} We added the object, target and source slots, postconditions taken from simulator replies, meta-procedures per family and a line listing the object's likely locations. 
Unlike the paper, the model runs at temperature $0$, not $0.7$, the store is frozen at test, the control policy is rule-based, and refinements are checked against observed actions.

\subsection{HomeWiki (Wiki)}
\label{sec:arm-wiki}

\textbf{Representation.}
HomeWiki, our wiki arm, records lessons as short pages in plain English that a model rewrites as evidence accumulates. The pages are Markdown files of a fixed set of types. There is a procedure page of numbered steps for each task family, caution pages for recurring mistakes (such as taking back an object already placed), an affordance page listing the tools the environment accepted for each transformation, and an index of which pages apply to which family and object. Each page has a word budget, so the text read before an episode stays small however long training runs.

\begin{figure}[!htb]
\centering
\begin{tikzpicture}[
  bx/.style ={draw=wikicol, rounded corners=2pt, align=center, text width=17.5mm,
              minimum height=10mm, inner xsep=1pt, inner ysep=2pt, font=\footnotesize, fill=white},
  sto/.style={draw=wikicol, very thick, rounded corners=3pt, align=center,
              text width=10mm, inner sep=1.5pt, font=\footnotesize, fill=wikicol!15},
  lane/.style={font=\footnotesize\bfseries, anchor=west, text=black!75},
  ar/.style ={-{Latex[length=1.6mm]}, thick, wikicol!80!black},
]
\node[lane] at (-1mm, 9.5mm) {Training};
\node[bx] (u1) at (9mm, 0mm)  {\nollmtag\ counts after each episode};
\node[bx] (u2) at (29.5mm, 0mm) {\llmtag\ rewrite pages every 25 episodes};
\node[bx] (u3) at (50mm, 0mm) {\nollmtag\ outcome and claim gates};
\node[lane] at (-1mm, -10.5mm) {Before each episode};
\node[bx] (r1) at (50mm, -20mm) {\llmtag\ choose up to three pages};
\node[bx] (r2) at (29.5mm, -20mm) {\nollmtag\ rank places to search};
\node[bx] (r3) at (9mm, -20mm) {\llmtag\ briefing of at most 90 words};
\node[sto, minimum height=31mm] (st) at (69mm, -10mm) {\textbf{Wiki}\ 13 pages,\ index,\ counts};
\draw[ar] (u1)--(u2); \draw[ar] (u2)--(u3); \draw[ar] (u3) -- (u3 -| st.west);
\draw[ar] (r1 -| st.west) -- (r1); \draw[ar] (r1)--(r2); \draw[ar] (r2)--(r3);
\end{tikzpicture}%
\caption{Our wiki implementation. 
In training, counts are updated every episode, and every $25$ episodes model calls rewrite pages that two gates then check. Before each episode, two model calls and a search order produce the briefing.}
\label{fig:wikipaths}
\end{figure}
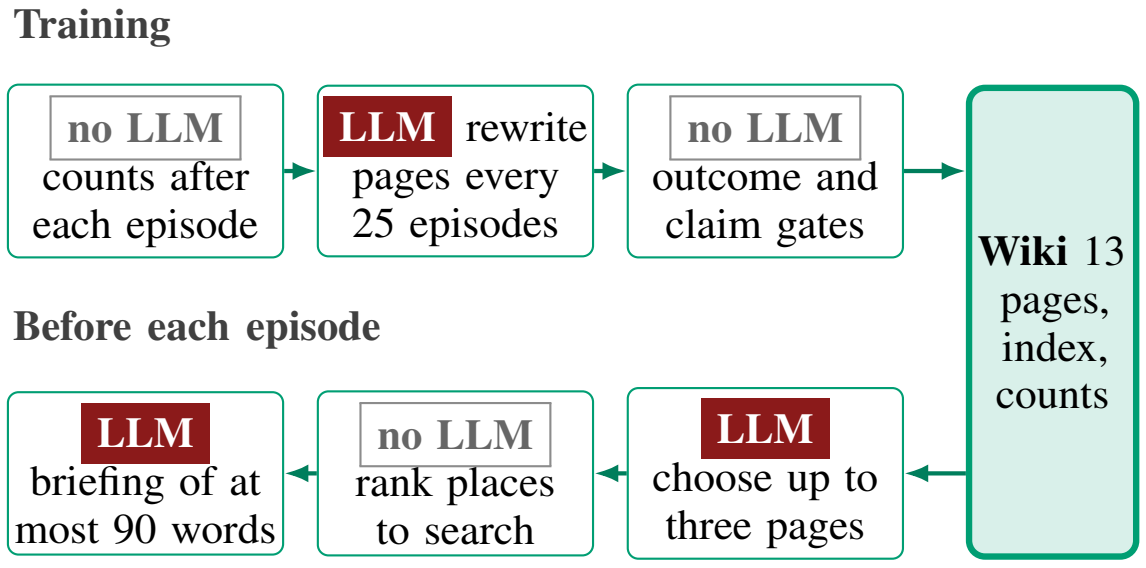

\textbf{Update.}
Each episode appends a journal entry and, without a model call, updates counts of where each object type was seen and of the command forms the simulator accepted. Pages are rewritten every $25$ episodes, so that a lesson must hold across several episodes. This also keeps training to $2.2$ calls per episode. One call lists up to six lessons from the batch,
tagging each failed episode with a label such as \emph{transformation never issued}, and one call per lesson rewrites a page. Two rule-based gates then check each rewritten procedure page. The outcome gate removes a step from a family that had no success in the batch, unless the simulator has accepted that step's command form before. The claim gate removes a step that names a tool the environment never accepted for that action, such as heating with a sinkbasin. Each family has only one procedure page, so one faulty page can fail most of that family's tasks, and the gates cannot catch a wrong step that uses a command the simulator accepts (Section~\ref{sec:stores}).

\textbf{Retrieve.}
Before the first step, the family's page and the affordance page are read, 
and one call chooses up to three further pages. 
The receptacle types present in the room are 
ranked by the expected steps to find the target. This grows with how many receptacles of that type the room has and shrinks with how often the object was seen in that type, and 
up to three receptacles to check first are named. 
A second call condenses the pages and this search order into a briefing of at most $90$ words, used for the whole episode. Figure~\ref{fig:wikipaths} shows both paths.

\textbf{Example.} The clean page has the step \emph{4. Clean the object with the appropriate tool (e.g., sinkbasin)}, and for the egg task the briefing began \emph{Take the egg from fridge 1. Move it to sinkbasin 1.} [\dots].

\textbf{Additions and omissions.} The Wiki's
page types, word budgets, prompts, failure labels, gates and search-cost ranking are all our own, so nothing is left out of a source.

\section{Experimental Setup}
\label{sec:protocol}

This section instantiates the harness $\mathcal{H}$ of \eqref{eq:harness} and states how the results are measured and tested.

\subsection{Environment and tasks}
All experiments use ALFWorld \cite{alfworldpaper} (package version $0.4.2$) in text-only mode. The agent receives a text observation, and selects from a list of admissible actions. 
Tasks belong to six families: pick-and-place, examine-in-light, clean-then-place, cool-then-place, heat-then-place and pick-two-and-place. 
Many objects are held inside closed receptacles and no target's place is given, so a task cannot be completed without search. Four of the six
families require a fixed sequence through a particular appliance. 
 
Training uses a fixed set of $N_{\text{tr}} = 500$ distinct tasks from the \emph{train} split, drawn from $438$ task folders. Tasks within the same folder have the same goal, but different initial positions for objects and for the agent.
The training sample is not proportional, and examine tasks are under-represented 
($8.6\%$ of the sample, against $15\%$ of the full split).
Evaluation uses all $N_{\text{ev}} = 134$ tasks of the \emph{valid\_unseen} split, 
set in four rooms not seen in training, though each object and appliance type in them is. These are $18$ examine, $24$ pick-and-place, $31$ clean, $21$ cool, $23$ heat and $17$ pick-two.

Each memory arm is run in three replicates, each training a fresh store and then evaluating it. The replicates use the same tasks and 
differ only in task order, set by seeds $42$, $43$ and $44$, the same for all arms. 
The control has no store to build.

As MACLA consolidates procedures over many tasks, it trains on more trajectories and also reports seen rooms \cite{macla}, 
so one further run per arm trains on $1{,}500$ tasks stratified by family. 
These runs and one more control run use the $140$ tasks of \emph{valid\_seen}, whose rooms appear in training.

\subsection{Prompt, models and logging}
\label{sec:loop}

The constructor $\rho$ orders the arguments of \eqref{eq:policy} as $m_t$, $g$, $p_t$, $h_t$, $o_t$, $A_t$. The system prompt gives the answer format with one example, asks for the action that makes the most progress, requires an exact match of object names, and notes that recalled knowledge may be wrong. It states no environment mechanics or search rules, so task guidance comes only from the memory. The progress summary $p_t$ holds the object held, the places visited, and a warning when the last four actions cycle between two commands. The model answers with an action number, with reasoning off. 
A number outside the list is asked for once more and then clamped, and a reply that is not a number is matched to an admissible action by its text, or failing that to the closest one.

A configuration loader holds the harness $\mathcal{H}$ of \eqref{eq:harness} fixed across all four arms, so a run whose arm changes any setting, or the ALFWorld version, does not start. The action model $\pi$ is \texttt{qwen3:14b} \cite{qwen3} at temperature $0$, the memory budget $B$ is $1{,}024$ Qwen3 tokens, the step limit $T_{\max}$ is $50$, and the history $H$ holds $20$ action--reply pairs. The memory-side model uses the same weights at temperature $0$, with a $32{,}768$-token context window, one request at a time, and at most $512$ output tokens, or $4{,}096$ for the Wiki's page rewrites. Both are served by Ollama~$0.9.5$ on one NVIDIA L40S GPU ($48$\,GB) with $8$ CPU cores and $64$\,GB of RAM, 
and all times refer to this hardware.

Memory-side calls go to a second server on the same GPU, because a shared server at temperature $0$ sometimes answered an identical action prompt differently after other requests. With separate servers, every memory arm with an empty store chose exactly the control's actions. 
Each episode logs every prompt, the memory text, what $\textsc{update}$ wrote, 
and each call's tokens and time. All reported numbers come from these logs.

\subsection{Metrics and statistical analysis}
\label{sec:metrics}
 
Success rate alone does not show whether a memory is practical to deploy. Besides overall and per-family success, we report steps per solved task, model calls and tokens per episode, memory tokens added to each prompt, wall-clock time split into memory and action time, and how readily a person can inspect each store. The memory-side calls $n^{\text{mem}}$ are counted apart from the action calls. Calls to the small embedding models (\texttt{nomic-embed-text} \cite{nomic} for the KG, Sentence-BERT MiniLM \cite{sbert} for the PM) are not counted in $n^{\text{mem}}$ but are included in the wall-clock time, so a count of zero means no LLM calls, not no retrieval.

Rates are the mean over three replicates, with the lowest and highest results in brackets. 
Every comparison is paired, so two arms are compared on the same tasks. Within each replicate we use an exact McNemar test on the tasks that exactly one of the two arms solved. To pool the replicates, we average each task's success over them and compare two arms task by task, with a sign-flip permutation test ($100{,}000$ flips) for the $p$ value and 
a bootstrap ($20{,}000$ resamples) for the $95\%$ interval.

\section{Results}
\label{sec:results}

We report success, cost and store contents over three replicates, with the paired tests of Section~\ref{sec:metrics}.

\begin{table*}[t]
\caption{
Evaluation on all $134$ \textnormal{\emph{valid\_unseen}} tasks over three replicates. Success is the mean with the lowest and highest replicate in brackets. $\Delta$ is the paired difference from the no-memory control, with its bootstrap $95\%$ interval and sign-flip $p$ value (Section~\ref{sec:metrics}). KG and Wiki are both in bold because they do not differ significantly. Steps are averaged over each arm's own solved tasks, because most failed episodes run to the $50$-step limit.}
\label{tab:headline}
\centering
\small
\setlength{\tabcolsep}{6pt}
\begin{tabular}{@{}lcrrrcr@{}}
\toprule
Memory & Solved per replicate & Success (\%) & $\Delta$ (pp) & $95\%$ interval & $p$
       
& Avg. steps per solved task \\
\midrule
\textcolor{wikicol}{\textbf{Wiki}} & 74 / 74 / 55 & \textbf{50.5} [41.0, 55.2] & $+39.1$ & [$+30.6$, $+47.3$] & $< 0.001$ & 14.0 \\
\textcolor{kgcol}{\textbf{KG}}     & 75 / 69 / 55 & \textbf{49.5} [41.0, 56.0] & $+38.1$ & [$+30.3$, $+45.8$] & $< 0.001$ & 11.6 \\
\textcolor{pmcol}{\textbf{PM}}     & 28 / 30 / 30 & 21.9 [20.9, 22.4] & $+10.4$ & [$+3.7$, $+17.2$]  & $0.003$   & 17.6 \\
No memory                          & 15 / 15 / 16 & 11.4 [11.2, 11.9] & --      & --                 & --        & 22.0 \\
\bottomrule
\end{tabular}
\end{table*}

\subsection{Overall success rate}

Table~\ref{tab:headline} compares each architecture with the control, which is the same agent with an empty memory block. 
The KG adds $38.1$ percentage points (pp) and the Wiki $39.1$, both at $p < 0.001$. The PM adds $10.4$ pp at $p = 0.003$. Each arm also beats the control in every replicate (McNemar), the KG and the Wiki at $p < 0.001$ and the PM at $p \le 0.025$. The KG and the Wiki do not differ significantly. 
The Wiki leads by $1.0$ pp ($95\%$ interval $[-6.5, +8.5]$, $p = 0.85$). 

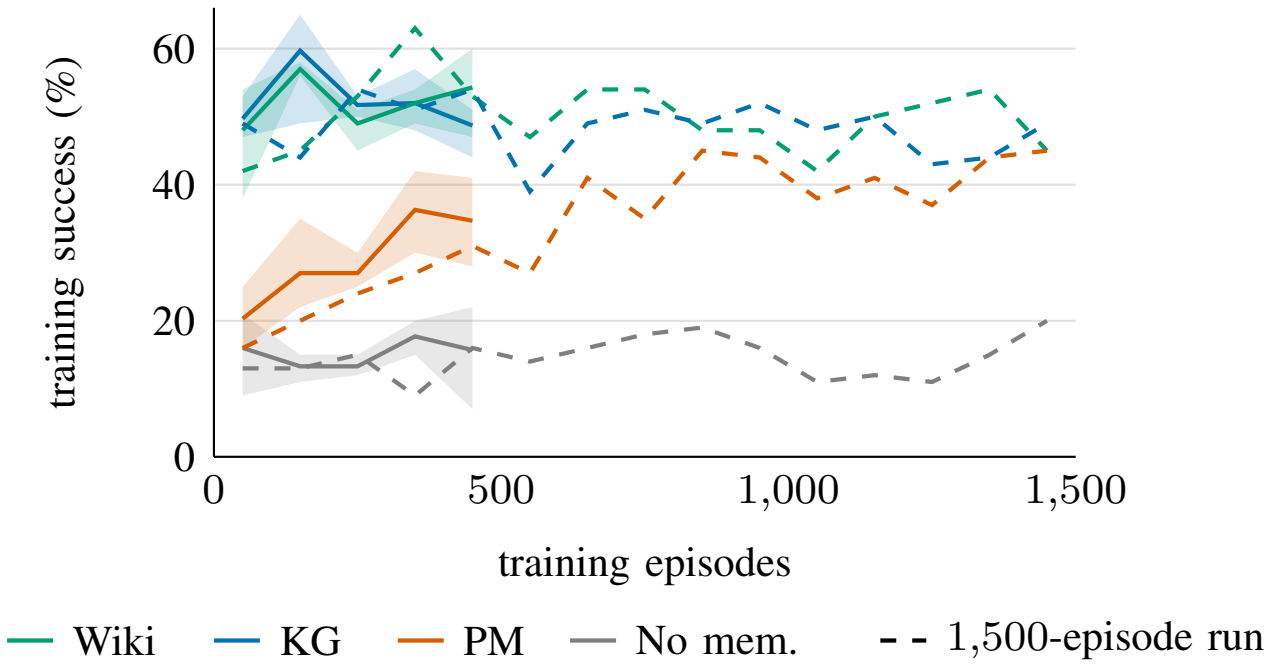
\begin{figure}[!htb]
\centering
\begin{tikzpicture}[font=\footnotesize]
\begin{scope}[x=0.76mm, y=0.45mm]
\draw[black!12] (0,0) -- (75.0,0);
\node[left] at (0,0) {0};
\draw[black!12] (0,20) -- (75.0,20);
\node[left] at (0,20) {20};
\draw[black!12] (0,40) -- (75.0,40);
\node[left] at (0,40) {40};
\draw[black!12] (0,60) -- (75.0,60);
\node[left] at (0,60) {60};
\node[below] at (0.0,0) {$0$};
\node[below] at (25.0,0) {$500$};
\node[below] at (50.0,0) {$1{,}000$};
\node[below] at (75.0,0) {$1{,}500$};
\draw (0,0) -- (75.0,0); \draw (0,0) -- (0,66);
\node[rotate=90] at (-13,33) {training success (\%)};
\node at (37.5,-16) {training episodes};
\fill[nmcol, opacity=0.18] (2.50,21.0) -- (7.50,15.0) -- (12.50,15.0) -- (17.50,20.0) -- (22.50,22.0) -- (22.50,7.0) -- (17.50,15.0) -- (12.50,12.0) -- (7.50,11.0) -- (2.50,9.0) -- cycle;
\draw[nmcol, thick] (2.50,16.0) -- (7.50,13.3) -- (12.50,13.3) -- (17.50,17.7) -- (22.50,15.7);
\fill[pmcol, opacity=0.18] (2.50,25.0) -- (7.50,35.0) -- (12.50,30.0) -- (17.50,42.0) -- (22.50,41.0) -- (22.50,28.0) -- (17.50,30.0) -- (12.50,25.0) -- (7.50,22.0) -- (2.50,16.0) -- cycle;
\draw[pmcol, thick] (2.50,20.3) -- (7.50,27.0) -- (12.50,27.0) -- (17.50,36.3) -- (22.50,34.7);
\fill[kgcol, opacity=0.18] (2.50,53.0) -- (7.50,65.0) -- (12.50,53.0) -- (17.50,57.0) -- (22.50,51.0) -- (22.50,44.0) -- (17.50,48.0) -- (12.50,50.0) -- (7.50,49.0) -- (2.50,47.0) -- cycle;
\draw[kgcol, thick] (2.50,49.7) -- (7.50,59.7) -- (12.50,51.7) -- (17.50,52.0) -- (22.50,48.7);
\fill[wikicol, opacity=0.18] (2.50,54.0) -- (7.50,58.0) -- (12.50,51.0) -- (17.50,54.0) -- (22.50,60.0) -- (22.50,47.0) -- (17.50,49.0) -- (12.50,45.0) -- (7.50,56.0) -- (2.50,38.0) -- cycle;
\draw[wikicol, thick] (2.50,48.0) -- (7.50,57.0) -- (12.50,49.0) -- (17.50,52.0) -- (22.50,54.3);
\draw[wikicol, thick, dashed] (2.50,42.0) -- (7.50,45.0) -- (12.50,53.0) -- (17.50,63.0) -- (22.50,53.0) -- (27.50,47.0) -- (32.50,54.0) -- (37.50,54.0) -- (42.50,48.0) -- (47.50,48.0) -- (52.50,42.0) -- (57.50,50.0) -- (62.50,52.0) -- (67.50,54.0) -- (72.50,45.0);
\draw[kgcol, thick, dashed] (2.50,49.0) -- (7.50,44.0) -- (12.50,54.0) -- (17.50,51.0) -- (22.50,54.0) -- (27.50,39.0) -- (32.50,49.0) -- (37.50,51.0) -- (42.50,49.0) -- (47.50,52.0) -- (52.50,48.0) -- (57.50,50.0) -- (62.50,43.0) -- (67.50,44.0) -- (72.50,49.0);
\draw[nmcol, thick, dashed] (2.50,13.0) -- (7.50,13.0) -- (12.50,15.0) -- (17.50,9.0) -- (22.50,16.0) -- (27.50,14.0) -- (32.50,16.0) -- (37.50,18.0) -- (42.50,19.0) -- (47.50,16.0) -- (52.50,11.0) -- (57.50,12.0) -- (62.50,11.0) -- (67.50,15.0) -- (72.50,20.0);
\draw[pmcol, thick, dashed] (2.50,16.0) -- (7.50,20.0) -- (12.50,24.0) -- (17.50,27.0) -- (22.50,31.0) -- (27.50,27.0) -- (32.50,41.0) -- (37.50,35.0) -- (42.50,45.0) -- (47.50,44.0) -- (52.50,38.0) -- (57.50,41.0) -- (62.50,37.0) -- (67.50,44.0) -- (72.50,45.0);
\draw[wikicol, thick] (-18.0,-27.0) -- ++(4,0) node[right, text=black] {Wiki};
\draw[kgcol, thick] (0.0,-27.0) -- ++(4,0) node[right, text=black] {KG};
\draw[pmcol, thick] (16.0,-27.0) -- ++(4,0) node[right, text=black] {PM};
\draw[nmcol, thick] (31.0,-27.0) -- ++(4,0) node[right, text=black] {No mem.};
\draw[black, thick, dashed] (58.0,-27.0) -- ++(4,0) node[right, text=black] {$1{,}500$-episode run};
\end{scope}
\end{tikzpicture}%
\caption{
Training success in blocks of $100$ episodes, as the mean of three replicates with shading that spans them. Dashed lines are the single runs with $1{,}500$ episodes, trained on a separate list with the same family proportions.}
\label{fig:learn}
\end{figure}

With $1{,}500$ training episodes the PM improves to $33.6\%$, while the KG ($53.0\%$) and the Wiki ($53.7\%$) stay within their three-replicate ranges. The control, with nothing to train, scores $11.2\%$ in that run. 
During training, the KG and the Wiki plateau within the first $200$ episodes, while the PM continues rising 
(Figure~\ref{fig:learn}). 
On \emph{valid\_seen}, the $1{,}500$-episode runs reach $53.6\%$ with the Wiki, $46.4\%$ with the KG, and $45.7\%$ with the PM, against $14.3\%$ for the control. Seen rooms are therefore not simply the easier setting. The KG scores $6.6$ pp lower there and the Wiki is level, while the PM gains $12.1$.

\subsection{Success by task family}

Table~\ref{tab:family} shows what the overall rates hide. The control solves no pick-two task and achieves at most a $20.3\%$ success rate in any family. The Wiki leads on examine-in-light, clean-then-place and pick-two, and the KG leads on pick-and-place, cool- and heat-then-place.
Only two of these gaps reach $p < 0.05$, and neither survives correction for six tests. Consequently, neither leading arm can be said to beat the other on any family. Examine-in-light varies most between replicates (the Wiki solves $22$ to $78\%$). 

Most of the gain from memory comes from knowing where to look. For each episode we checked whether the task's object ever appeared in the simulator's feedback. Without memory the agent never saw it in $67\%$ of episodes, against $30\%$ with the Wiki, $32\%$ with the KG and $39\%$ with the PM. The same check explains much of the family pattern. On heat-then-place, $33$ of the Wiki's $47$ failed episodes never saw the object, against $18$ of the KG's $29$, so the KG's lead there comes mostly from finding the object. On pick-two the opposite holds.
The KG saw an object of the target type in $23$ of its $31$ failed episodes, against 16 of the Wiki's 17. This failure is likely due to ALFWorld only allowing a take action only when the agent holds nothing, so a pick-two episode needs to navigate to both targets and the destination within the step limit.

The PM's weakness lies in retrieval. It passes a procedure to the agent only when the procedure's preconditions match the current situation, 
so its text reached the agent on only $34\%$ to $39\%$ of steps. A meta-procedure bypasses that check, but one formed for only two to four of the six families, because the rule needs three identical successful sequences within a family's last $15$ episodes. Episodes that began with a procedure succeeded $29\%$ of the time, 
against $17\%$ otherwise. No cool or heat task ever began with one, because in every such episode the best-scoring procedure required the object to be in hand or in the appliance and the check does not fall through to the next, so it solves $1$ of its $63$ cool tasks.

\begin{table}[!htb]
\caption{
Evaluation success rate (\%) by task family over three replicates, with task counts in brackets. Darker cells are higher, and the best in each family is in bold. A dagger marks the two families where the Wiki and the KG 
differ with $p < 0.05$, neither surviving correction for six tests.}
\label{tab:family}
\centering
\footnotesize
\setlength{\tabcolsep}{3.2pt}
\begin{tabular}{@{}lcccccc@{}}
\toprule
       & Examine & Pick & Clean & Cool & Heat & Two \\
       & ($18$) & ($24$) & ($31$) & ($21$) & ($23$) & ($17$) \\
\midrule
\textcolor{wikicol}{\textbf{Wiki}}
  & \cellcolor{hm!26}\textbf{57} & \cellcolor{hm!26}57 & \cellcolor{hm!27}\textbf{60}
  & \cellcolor{hm!14}30 & \cellcolor{hm!14}32 & \cellcolor{hm!30}\textbf{67}$^\dagger$ \\
\textcolor{kgcol}{\textbf{KG}}
  & \cellcolor{hm!19}43 & \cellcolor{hm!28}\textbf{63} & \cellcolor{hm!23}52
  & \cellcolor{hm!17}\textbf{37} & \cellcolor{hm!26}\textbf{58}$^\dagger$ & \cellcolor{hm!18}39 \\
\textcolor{pmcol}{\textbf{PM}}
  & \cellcolor{hm!6}13 & \cellcolor{hm!16}35 & \cellcolor{hm!4}8
  & \cellcolor{hm!1}2 & \cellcolor{hm!14}30 & \cellcolor{hm!24}53 \\
No mem.
  & \cellcolor{hm!8}17 & \cellcolor{hm!7}15 & \cellcolor{hm!4}10
  & \cellcolor{hm!2}5  & \cellcolor{hm!9}20 & 0 \\
\bottomrule
\end{tabular}
\end{table}
\subsection{Inference cost}

\begin{table}[t]
\caption{
Cost, averaged over three replicates. Calls are memory-side model calls per episode. Succ.\ is training success (\%), h is training hours, tok.\ is memory tokens added to each evaluation prompt, and s is seconds per evaluation episode. The best memory arm in each column is in bold, and the control has nothing to build.}
\label{tab:cost}
\centering
\footnotesize
\setlength{\tabcolsep}{2.6pt}
\begin{tabular}{@{}lrrrrrr@{}}
\toprule
 & \multicolumn{3}{c}{Build (train)} & \multicolumn{3}{c}{Use (eval)} \\
\cmidrule(lr){2-4}\cmidrule(lr){5-7}
 & calls & succ. & h & calls & tok. & s \\
\midrule
\textcolor{wikicol}{\textbf{Wiki}} & 2.2  & 52.1 & \textbf{2.3} & 2.0 & 49 & \textbf{15.2} \\
\textcolor{kgcol}{\textbf{KG}}     & 30.9 & \textbf{52.3} & 20.6 & 1.0 & 519 & 77.9 \\
\textcolor{pmcol}{\textbf{PM}}     & \textbf{1.8} & 29.1 & 3.7 & \textbf{0.0} & \textbf{40} & 18.3 \\
No mem.                            & --   & --   & --  & 0.0 & 0 & 18.2 \\
\bottomrule
\end{tabular}
\end{table}
Table~\ref{tab:cost} separates building the store (training) from using it (evaluation), averaged over the three replicates. The KG makes $15{,}474$ memory calls in training, or $30.9$ per episode (one extraction per step plus the planner), and trains for $20.6$ hours. The Wiki makes $1{,}104$ calls and trains in $2.3$ hours, the fastest of the three. The PM makes the fewest calls, $911$, but still trains in $3.7$ hours. Its episodes run longer than the Wiki's, so the agent itself makes more action calls. 
The Wiki and the KG reach the same success, but the KG needs $14$ times as many build calls.

At evaluation the KG adds $519$ tokens to every prompt and takes $77.9$ seconds per episode. The Wiki adds $49$ tokens and takes $15.2$ seconds for the same success. The KG's retrieval, its planner call and its search at every step, takes $61.6$ of those $77.9$ seconds. No memory block reached the $1{,}024$-token budget, so the gate truncated nothing.

\subsection{Store contents}
\label{sec:stores}
\begin{figure*}[t]
\centering
\begin{tikzpicture}[
  page/.style={draw=black!60, rounded corners=2pt, align=left, text width=80mm,
               minimum height=19mm, inner sep=2pt, font=\footnotesize, fill=black!3, anchor=north},
]
\node[page] (pg) at (0mm, 0mm)
  {\textbf{\texttt{examine-in-light.md}}, replicate~3\\[2pt]
   \texttt{1. Use desklamp}\\
   \texttt{2. Take <obj> from <place>}\\
   \textcolor{red!70!black}{\texttt{3. Move <obj> to <place> if necessary to position under the desklamp}}\\
   \texttt{4. Examine <obj> with desklamp}};
\node[page] (pr1) at (89mm, 0mm)
  {\textbf{\texttt{examine-in-light.md}}, replicate~3, corrected by hand\\[2pt]
   \texttt{1. Find <obj> and take <obj> from <place>}\\
   \texttt{2. Keep <obj> in hand and go to the receptacle that holds the desklamp}\\
   \texttt{3. Use desklamp while holding <obj>}};
\draw[-{Latex[length=1.6mm]}, thick, black!60] (pg.east) -- (pr1.west |- pg.east);
\end{tikzpicture}%
\caption{Replicate~3's examine-in-light page and the steps as we corrected them by hand, quoted verbatim. An examine task succeeds only when the agent holds the object at the lit lamp, but step~3 suggests a \emph{move} command, which puts the object down. With this page the agent solved $4$ of the $18$ examine tasks, raised to $17$ of $18$ with the corrected steps.}
\label{fig:wiki}
\end{figure*}
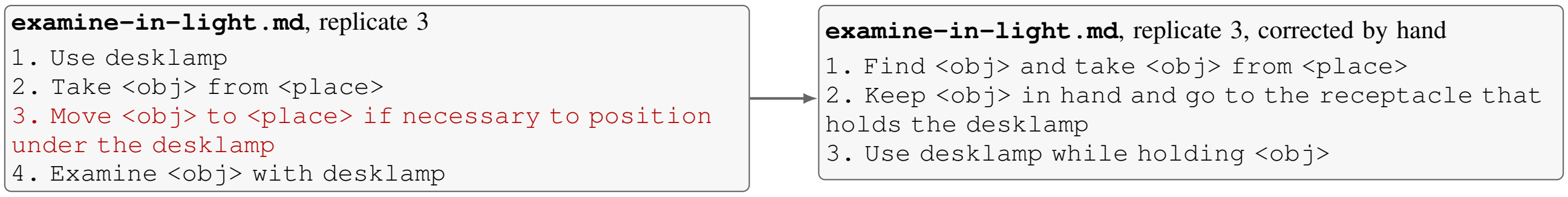

\textbf{KG.} Replicate~1's graph holds $444$ facts and $14{,}386$ past steps. All $8$ affords and requires facts pair a skill with the right appliance, and $365$ of the $391$ found-at facts name an object that the simulator reported at that place. The noise lies elsewhere. Precedes edges such as \emph{clean precedes heat} state orders that no task needs, and the per-step search returns many unrelated facts, which the planner turns into a short, specific plan.

\textbf{PM.} Replicate~1 holds $81$ procedures and $3$ meta-procedures. The best are short and correct, such as \emph{clean the \texttt{<object>} in the sink}, which succeeded in $13$ of its $17$ uses. Others have faults that the reliability score does not reveal. \emph{Find and move a clean \texttt{<object>} to \texttt{<target>}} has no cleaning step, yet it was used $62$ times with a reliability of $0.58$. The preconditions, written by the model, are often noisy, and one heat procedure requires the microwave to be both open and closed.

\textbf{Wiki.} The whole store is $13$ pages and $1{,}645$ to $1{,}970$ words, and reading it explains the Wiki's weak replicate~3 (Figure~\ref{fig:wiki}). Its examine page never says to carry the object to the lamp and suggests moving it instead. Since a move command puts the object down, the agent put the object back where it had found it, $91$ times in all, and $12$ of the $14$ failed tasks never reached the desk that holds the lamp. A broad page on handling objects was read in $84$ of the $134$ briefings, displacing the page on where objects are found. The KG fell as much in that replicate, for reasons we have not identified.

The fault is also correctable. Replicate~3's examine page cost $9$ to $10$ of the $18$ examine tasks against the other replicates, and the success rate gave no hint of why. Deleting the move step alone changed nothing, so we rewrote the three steps by hand and re-evaluated the same store without retraining (Figure~\ref{fig:wiki}). Examine rose from $4$ to $17$ of $18$, and overall success from $41.0\%$ to $50.7\%$ ($p = 0.002$). We wrote the fix after reading evaluation episodes, so we also checked it on the separate \emph{valid\_seen} tasks, where examine rose from $4$ to $9$ of $13$. 
ExpeL lists the ability to inspect and modify stores as a strength of the natural-language format, but does not test this claim \cite{expel}.

The faulty step is not unique to our agent. WikiSkill's ALFWorld study found the same loop---take, examine, move---with a 27B model on the same tasks, and its learned rule was to never return an object to where it was found \cite{wikiskill}. 

\section{Discussion}
\label{sec:discussion}
We discuss what the results show about memory design, 
what they mean for choosing a memory in practice, and the limitations that future work could explore.

\subsection{Interpretation of results}

 Prior evaluations rank memories by success rate \cite{evomemory,evomembench}. We extend this by examining what each memory provided the agent. Section~\ref{sec:results} suggests that the KG and the Wiki win mainly by telling the agent where to look. To test this, we checked whether the plan or briefing named a type of place, such as a countertop,
where the task's object starts in that room, over the $402$ evaluation episodes of each arm. 

The first place named was correct in $47\%$ of the Wiki's episodes and $35\%$ of the KG's, and in those the agent succeeded $76\%$ and $74\%$ of the time, while the control solved the same tasks only $11$ and $10\%$ of the time. When the correct place came later in the Wiki's list, success fell to $38\%$. When only incorrect places were named, it fell to $11\%$ with the Wiki and $25\%$ with the KG, against $13$ and $14\%$ for the control. The KG's plan named no place in $44\%$ of its episodes, which still succeeded $42\%$ of the time against $10\%$ for the control, so its past steps and facts also help.

We tested this for the Wiki by evaluating its three trained stores again with the search order removed from the briefing and nothing else changed. Success fell from $50.5$ to $33.8\%$, a drop of $16.7$ pp ($95\%$ interval $8.5$ to $24.9$, $p < 0.001$) that occurred in every replicate, and the agent never saw the task's object in $53\%$ of episodes, against $30\%$ before. For the KG the link remains a correlation, because its places appear inside a plan the model writes and cannot be removed on their own.
EvoMemBench found that frozen ALFWorld memory transfers less stably across task types than tool-use memory \cite{evomembench}, 
whereas our graph and wiki transfer within types to unseen rooms and gain $38$ to $39$ pp. A likely reason is that 
our training covers all six evaluation families, so each task meets memory constructed from its own type.

We can now compare our results with the sources each arm is drawn from. MACLA reports a far larger gain than we measure \cite{macla}. However, its store keeps learning through the test stream, and it trains on $2{,}851$ trajectories against our $500$. AriGraph searches a growing graph at every step \cite{arigraph} and Optimus-1 adds to its memory after each task \cite{optimus}, while our frozen graph still gains $38.1$ pp, so the gain does not depend on the graph growing as the agent acts. WikiSkill found that letting its inference agent read the wiki during training lowered its average on four non-embodied benchmarks \cite{wikiskill}, whereas removing the search order from our briefing cost $16.7$ pp. The difference is in how the wiki is used. WikiSkill's agent is given skills refined from its wiki, while ours is briefed from the wiki before every episode.

Our PM depends on the agent's own successes and on retrieval. EvoMemBench ranks procedural memory first among memory types on embodied tasks, with its store updated after every episode \cite{evomembench}. Ours is frozen, learns only from steps the agent completed correctly, and passes most procedures only when their preconditions hold, which never happened at the start of a cool or heat task (Section~\ref{sec:results}). Even so, it was the only arm whose single $1{,}500$-episode run rose beyond its replicate range, from $21.9$ to $33.6\%$.

None of the memory benchmarks we reviewed would have found the faulty page. Recall over long conversations \cite{locomo}, factual against reflective memory \cite{membench} and multi-session agentic tasks \cite{memoryarena} are scored on what the agent produces and what the store costs, so a store that is wrong in a readable way scores the same as one that is wrong in an unreadable way.

Read against the question we asked, the comparison yields three insights. The architecture decides most of what the planner achieves, since the same frozen agent moves from $11.4$ to about $50\%$ when only the memory changes. It decides far less about what that costs, because two architectures that finish level differ by a factor of $14$ in build calls. Neither number tells a team whether its store is sound. Only reading it showed that.

\subsection{Deployment considerations}
\label{sec:deploy}

No arm is best on every measure, 
so the choice depends on cost and on who must trust the robot.

\textbf{Each memory suits a different deployment.} The KG suits accuracy with an offline build, since it is level with the Wiki but costs $15{,}474$ build calls and $519$ tokens per prompt. The PM is cheap but learns only from what the agent did correctly, so it suits an agent that already succeeds often or 
one that has a long training period, though three times the training still left it below the other two. The Wiki suits an agent whose memory people must check or change, since its store is $1{,}600$ to $2{,}000$ words of plain text that a person can read in one sitting and correct, which matters where staff must approve what a robot does, as in aged care or hospitals.

\textbf{A wrong lesson in the Wiki can be found and fixed by hand.} A faulty page cost a task family and was repaired by hand without retraining (Section~\ref{sec:stores}), so a deployed store can be audited and corrected in place, and knowledge added the same way by writing a page and listing it in the index.

Faults in the PM can also be identified (Section~\ref{sec:stores}), 
but its store is a Python object file, so reading it requires code and changing it means editing objects rather than sentences. 
A KG fault would be spread across many weighted facts, with no single place to correct it.


\textbf{Where the computation happens matters on a robot.} 
The Wiki makes its two memory calls before an episode starts, while the KG searches at every step. 
On a robot that runs its planner on board, the Wiki leaves each step's compute free for perception and control.


\textbf{A learned store should be checked before it is used.} Changing only the order of training tasks moved the Wiki and the KG by about $15$ pp (Table~\ref{tab:headline}). The PM and the control moved by under $2$, and the KG and the Wiki swap places between replicates~1 and~2, so a single run could have ranked either one first. A robot that builds its memory once inherits whichever of these outcomes it gets. A deployed store should therefore be scored on held-out tasks first, and a Wiki can also be read for faults like replicate~3's before it reaches deployment.

\subsection{Limitations and future work}

Several things could have moved the numbers we report, and the harness answers each one. The wiki is our own design and received the most development, so a developer bias in its favour is possible. The framework limits the effects of such a bias. Training is performed on a randomly selected set of tasks, and evaluation on the full \emph{valid\_unseen} split. For the two adapted arms, we aimed for faithful adaptations by following the source papers wherever specific details were provided.

For the PM, two faults found in its training logs after the first full runs were fixed and the arm re-run: a credit rule that counted an effect produced before the procedure was shown, which MACLA's Algorithm~1 does not, and a cleaning rule that stored put-down and pick-up loops as procedures. The reported numbers are from the corrected runs, which scored $21.9\%$ at $500$ episodes against $18.9\%$ before. At temperature $0$ the runs are repeatable. The control's $134$ evaluation episodes were identical when re-run on a later version of the code. Six per-family comparisons could produce a difference by chance, so we count one only if it survives correction for six tests, and none did (Section~\ref{sec:results}).

A larger sample could provide more representative per-family results. Examine-in-light moves most between replicates. It is the family our training under-samples at $43$ of $500$ episodes, and all $18$ of its evaluation tasks share one room, so a single page or plan decides it.

The leading arms spread by $14$ to $15$ pp across replicates and the $1{,}500$-episode results are single runs, so more replicates would tighten both comparisons. 
All arms use one 14B model, a single setting of the harness. Memory can only add success on tasks the agent would otherwise fail, and our control fails $89\%$ of them. EvoMemBench's strongest memory-free baseline already solved more than half of every ALFWorld family, and it found memory helps most where the task is hard for the model \cite{evomembench}. Gains of our size should therefore be expected only where the agent fails often without memory.
The PM is an exception. It learns from its own successes, so a stronger model would likely help it the most. 
Text-mode ALFWorld gives exact names and confirms each action, 
so a real robot needs perception and a success signal. It could also keep learning after deployment, which our frozen protocol leaves untested.

A step towards a robot is ALFRED \cite{alfredpaper}, the 3D world ALFWorld maps, so these memories could serve an agent whose vision-language model recognises objects and judges whether an action worked.

For the Wiki, replicate~3 suggests checking each rewritten page against successful training episodes.
Future work includes a benchmark for the abilities that only a human-readable and editable store has, and a test of whether the pages of two agents trained in different homes can be merged into one store.

\section{Conclusion}
To determine the insights that can be gained from a fair comparison of memory architectures, we compared three in a harness where only the memory architecture varies. The framework is reusable. The harness, the tasks and the budget are fixed and checked by code, so a new memory design can be scored against the numbers reported here under the same conditions.

A knowledge graph adapted from AriGraph and Optimus-1, together with our HomeWiki, lifted a frozen 14B agent from 
the no-memory baseline of 11.4\% to approximately 50\%,
with no statistically significant difference between them. Most of their gain came from telling the agent where to look. A procedural memory rebuilt from MACLA gained far less, held back by the conditions that decide when its procedures are used, though it alone improved with more training. The wiki matched the graph at a fraction of its build cost, and because it is human-readable, 
one faulty page was found and fixed by hand, which recovered its task family without retraining. This property matters wherever a robot works in unseen rooms and someone must answer for what it does. The wiki's briefing holds only two things, the places where the object is most likely to be and the steps for that kind of task. This was sufficient to match the graph, which added ten times as much text to every prompt and searched its store at every step. 


\section*{Acknowledgment}
Generative AI (Anthropic's Claude) was used to help write the experiment and analysis code and to edit the text. The authors checked all code, numbers and text and take full responsibility for them. Computation was performed on the Monash MASSIVE M3 cluster.


\bibliographystyle{IEEEtran}
\bibliography{FYP-B/references}

\end{document}